\documentclass{article}
\usepackage{spconf,amsmath,amssymb,graphicx,booktabs,wrapfig,hyperref,balance}
\graphicspath{{Figures/}}
\hypersetup{hidelinks}

\title{OBJECT PERSISTENCE UNDER CORRELATED RGB-D MISSES: A MATCHED-COUNT STUDY OF EVIDENCE ACCUMULATION}

\name{Abdul Basit \qquad Ahbab Al Mohammad Siddiquee \qquad Muhammad Shafique}
\address{abdul.basit@nyu.edu \quad aas10205@nyu.edu \quad muhammad.shafique@nyu.edu\\
eBRAIN Lab, Division of Engineering, NYUAD, Abu Dhabi, UAE}

\begin{document}
\ninept
\maketitle

\begin{abstract}
A robot revisiting a scene must decide whether a previously observed object remains at its remembered location or was simply missed by perception. Consecutive RGB-D misses can share viewpoint, occlusion, and frontend failure modes, so treating them as independent may overstate evidence for departure. We study how repeated misses should update remembered-object belief. Under a common observation and localization model, we compare IID accumulation, redundancy-aware thinning, adaptive detection probability, and two-state Markov reliability. A matched-count stress test fixes scene evolution, route, and miss count while placing 30\% of eligible misses either across dispersed frames or in one contiguous run. Because missed frames are not opportunity-matched, the test measures cluster sensitivity rather than a pure order effect. IID has the lowest dispersed-miss NLL (0.841) but incurs a 3.073 cluster penalty. Thinning reduces this penalty to 1.020, while adaptive and Markov models are less cluster-sensitive but fit dispersed misses worse. With the fixed RGB-D frontend and moderate pose error, adaptive detection probability has the lowest observed NLL (1.636), with no resolved Markov improvement. These results show that correlated misses should not automatically count as fresh independent evidence.
\end{abstract}


\section{Introduction}
\label{sec:introduction}
Persistent robot memory must revise an object's state when the world changes without erasing it whenever perception fails. A miss may mean that the object left its remembered location, the view was uninformative, or the frontend remained degraded. Dynamic maps and scene memories represent appearance, motion, and disappearance \cite{rosinol2020dsg,schmid2024khronos,yan2025dovsg,liu2024dynamem}. PBD-AG uses geometric visibility gating to suppress false deletion under occlusion \cite{bao2026pbd}; we instead study how admitted negative evidence should accumulate over time.

Metric-semantic maps and scene graphs support long-horizon object reasoning \cite{hughes2022hydra,gu2024conceptgraphs}; Khronos, DynaMem, and DovSG update memories as objects move, appear, or disappear \cite{schmid2024khronos,liu2024dynamem,yan2025dovsg}. Our narrower target is the posterior at one remembered footprint. Sequential Bernoulli filtering supplies this posterior under missed detections and clutter \cite{ristic2013bernoulli}. Adaptive filters estimate unknown or time-varying detection probability \cite{vo2013robust,li2021robustpmbm,xue2024tpmbm,li2025adaptive}, whereas hidden Markov models represent persistent detection regimes \cite{rabiner1989hmm,blanding2009fluctuating}. We compare these established dependence remedies under one persistence model rather than introduce a new Bayesian filter.

\begin{figure}[t]
  \centering
  \includegraphics[width=0.95\columnwidth]{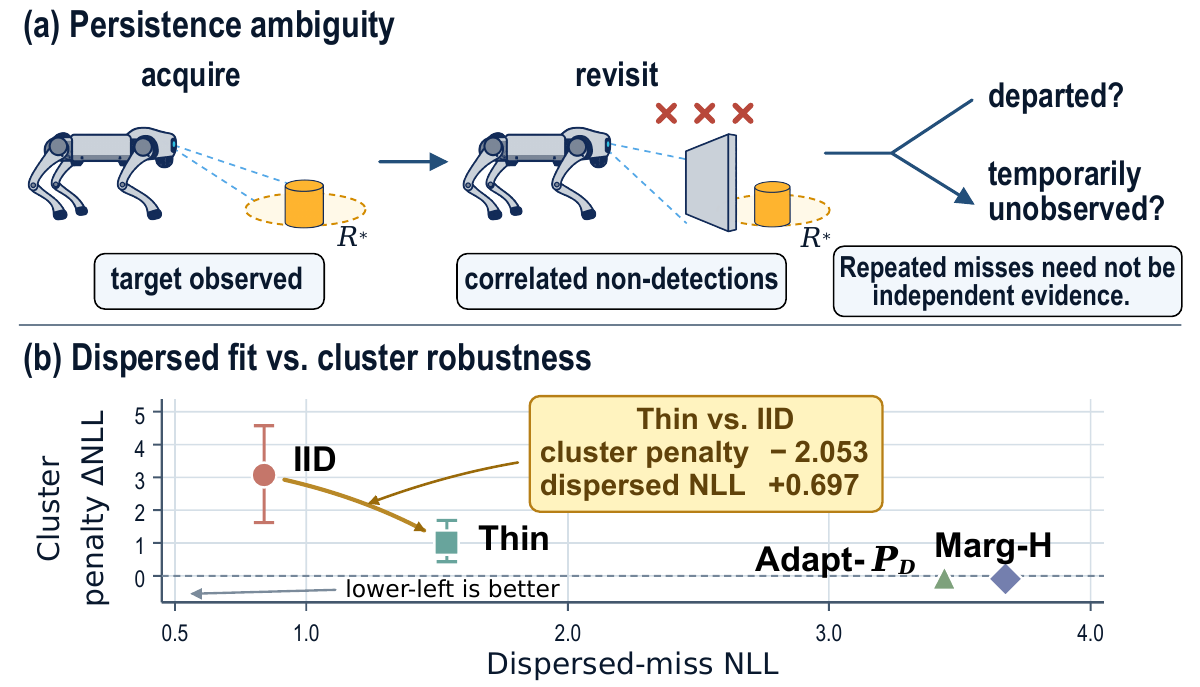}
 \caption{Motivation and dispersed/clustered trade-off. Thinning reduces IID's fixed-count cluster penalty by 2.053 NLL at a 0.697 dispersed-miss NLL cost; whiskers show stratified 95\% CIs.}
  \label{fig:motivation}
\end{figure}

IID has the lowest dispersed-miss NLL but is sensitive to clusters; dependence-aware updates reduce cluster sensitivity at higher dispersed-miss NLL (Fig.~\ref{fig:motivation}). The comparison fixes physical history and miss count while changing where misses occur along the same route.
Unlike a miss-rate comparison, fixed count tests how strongly the same number of misses changes posterior belief when temporal placement changes. The object of comparison is probabilistic evidence accumulation, not detection frequency.

Evaluations can nevertheless confound dependence with visibility, trajectory, or marginal miss rate. If observations are conditionally independent given shared nuisance $\eta$ with conditional miss probability $m(\eta)$, then for a present object and $n>1$ misses,
\begin{equation}
 P(0^n\mid\mathrm{present})=\mathbb E[m(\eta)^n]\geq\{\mathbb E[m(\eta)]\}^n.
 \label{eq:jensen}
\end{equation}
Thus an IID approximation can understate the likelihood of an all-miss sequence under presence and overstate evidence for departure. The inequality shows why repeated misses that share a latent failure cause should not be counted as independent. Persistent-state models additionally make likelihood depend on sequence order, not only miss count. Our stress test fixes scene state, route, miss count, and post-departure observations, but not selected-frame opportunity.

\textbf{Main Contributions:} (i) a fixed-count random-versus-cluster intervention with shared physical histories; (ii) a matched comparison of IID, thinning, adaptive $P_D$, and Markov reliability under a common prior, observation interface, and localization likelihood; and (iii) fixed-frontend evidence quantifying the trade-off between dispersed-miss NLL and cluster sensitivity. The contribution is comparative evidence rather than a new filter; the native Marg-H--Adapt-$P_D$ difference remains statistically unresolved.

\begin{figure*}[t]
  \centering
  \includegraphics[width=1\textwidth]{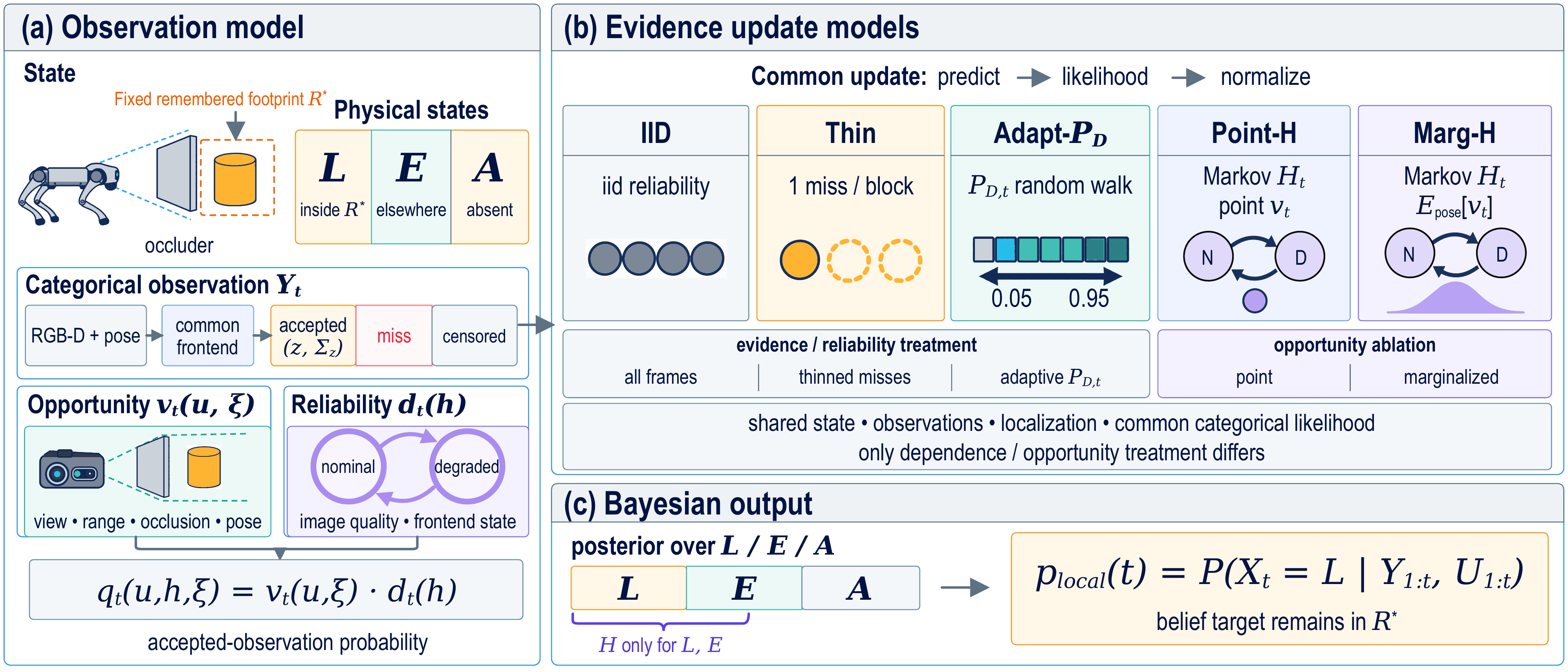}
  \caption{Object persistence methodology. Categorical RGB-D evidence at a remembered footprint updates $p_{\mathrm{local}}$. Five filters share state, likelihood, and recursion, varying only dependence and opportunity treatment.}
  \label{fig:method}
\end{figure*}

\section{Object Persistence Methodology}
\label{sec:method}

We separate object location, observation opportunity, and frontend reliability. The shared flow (Fig.~\ref{fig:method}) (1) encodes target/frame states, (2) factors acceptance, (3) integrates spatial and pose uncertainty into one likelihood, and (4) predicts, updates, and normalizes belief. Methods vary only dependence and opportunity treatment.

\subsection{Local state and observation interface}

$R^*$ is the acquisition-time world-aligned extent padded by 10 cm per side. State $X_t\in\{L,E,A\}$ denotes the target inside $R^*$, elsewhere, or absent. The reported belief is
\begin{equation}
 p_{\mathrm{local}}(t)=P(X_t=L\mid Y_{1:t},U_{1:t}).
 \label{eq:plocal}
\end{equation}
$U_t$ gives pose/opportunity context. An accepted frame has a target-associated detection and valid 3-D localization $(z_t,\Sigma_t)$; a miss lacks one; a censored frame has no valid binary measurement. Grounding DINO \cite{liu2024groundingdino}, deterministic association, SAM 2 \cite{ravi2025sam2}, and depth unprojection yield 3-D centers. Censoring is likelihood-neutral; acquisition failures affect coverage, not persistence error.

\subsection{Opportunity--reliability factorization}

Opportunity asks whether the view can reveal the target; reliability asks whether the frontend then succeeds. For location $u$ in present state $x\in\{L,E\}$, reliability state $h$, pose sample $\xi$, target-excluded map $\hat M_t$, and quality features $\phi_t$, their product is
\begin{equation}
 q_t(u,h,\xi)=\underbrace{P(O_t=1\mid u,\xi,\hat M_t)}_{\text{geometric opportunity}}
 \underbrace{P(D_t=1\mid O_t=1,h,\phi_t)}_{\text{residual frontend reliability}}.
\label{eq:q}
\end{equation}
$D_t=1$ is complete frontend acceptance, not merely a proposal. Opportunity uses frustum position, projected size, range, target-excluded occlusion, and valid depth; reliability uses blur, exposure, illumination, and frontend state. Let $\rho_t(u\mid x)$ be spatial density and $\{(w_t^j,\xi_t^j)\}$ external cut-inference pose particles \cite{plummer2015cuts}; target evidence cannot update their weights. All methods share the spatial update: accepted nonlocal observations concentrate $\rho_t(\cdot\mid E)$, while misses deplete inspected cells. The pose- and state-integrated acceptance and accepted-location terms are
\begin{align}
 \bar q_t(x,h)&=\sum_j w_t^j\!\int_{\mathcal X_x}\!q_t(u,h,\xi_t^j)\rho_t(u\mid x)\,du, \label{eq:qbar}\\[-2pt]
 a_t(z,x,h)&=\sum_j w_t^j\!\int_{\mathcal X_x}\!q_t(u,h,\xi_t^j)p(z\mid u)\rho_t(u\mid x)\,du. \label{eq:at}
\end{align}
where $\mathcal X_x$ is the support of state $x$. We use calibrated localization density $p(z_t\mid u)=\mathcal N(z_t;u,\Sigma_t)$. With false-accept probability $f_t$ under $A$ and location density $r_A(z)$, the common likelihood ratio is
\begin{equation}
\Lambda_t(x,h)=
\begin{cases}
\dfrac{a_t(z_t,x,h)}{f_t r_A(z_t)},&Y_t=\mathrm{accepted},\\[3pt]
\dfrac{1-\bar q_t(x,h)}{1-f_t},&Y_t=\mathrm{miss},\\[3pt]
1,&Y_t=\mathrm{censored}.
\end{cases}
\label{eq:likelihood}
\end{equation}
We set $\Lambda_t(A)=1$ under the shared false-accept model; reliability $H_t$ exists only for $L,E$. Thus censoring leaves belief unchanged, while misses contribute opportunity- and reliability-weighted negative evidence.

\begin{figure*}[t]
  \centering
  \includegraphics[width=0.85\textwidth]{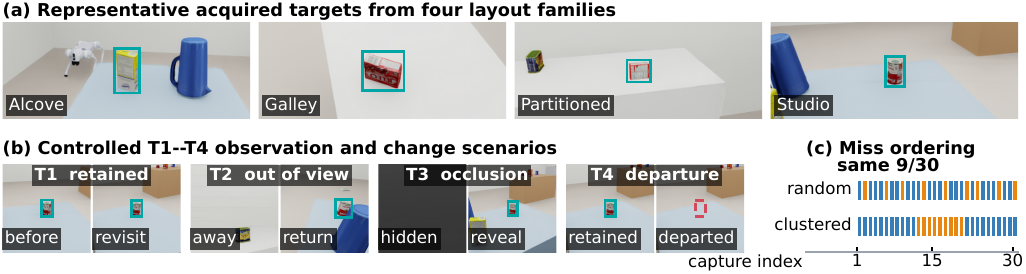}
  \caption{Simulation and controlled evidence construction. (a) Representative targets from four layout families. (b) Retained, out-of-view, occluded, and departed scenarios. (c) Random and centered-cluster streams contain the same 9 of 30 misses. Across fitting, development, and test splits, the benchmark contains 32 layouts and 192 base episodes captured at 2 Hz.}
  \label{fig:setup}
\end{figure*}

\subsection{Compared evidence-update models}

Table~\ref{tab:methods} isolates repeated-miss treatment. IID counts each miss as fresh evidence. Thin blocks repeats within 2 s unless the view changes by $0.05$ m/$10^\circ$; accepted observations always update. Adapt-$P_D$ lets detection probability drift through a reflected random walk over $P_{D,t}\in\{0.05,0.15,\ldots,0.95\}$. Marg-H switches between persistent nominal/degraded states; Point-H uses the same states without pose marginalization. IID draws $H$ independently from Marg-H's stationary distribution. Fitting NLL selects Thin thresholds and the Adapt-$P_D$ jump rate ($0.2\,\mathrm{s}^{-1}$).

Fitted emissions are 0.998/0.029 and $N\!\to\!D/D\!\to\!N$ rates are $0.0109/0.0477\,\mathrm{s}^{-1}$ (91.9/21.0 s dwell). Held-out-layout fits yield 0.960--0.979 emission separation and 0.198--0.916 log-likelihood gain per observation over one state. The shared $(L,E,A)$ prior is $(0.98,0.019,0.001)$; hazard $1/9000\,\mathrm{s}^{-1}$ gives a 180-s survival probability of 0.980.

\begin{table}[t]
\caption{Compared evidence-update assumptions.}
\label{tab:methods}
\centering
\setlength{\tabcolsep}{2.0pt}
\begin{tabular}{@{}llll@{}}
\toprule
Method & Opportunity & Reliability & Dependence \\
\midrule
IID & Marg. & stationary $H$ marginal & IID $H$ \\
Thin & Marg. & stationary $H$ marginal & 2 s/view thinning \\
Adapt-$P_D$ & Marg. & adaptive $P_{D,t}$ & reflected RW \\
Point-H & Point & $H_t\in\{N,D\}$ & Markov \\
Marg-H & Marg. & $H_t\in\{N,D\}$ & Markov \\
\bottomrule
\end{tabular}
\end{table}

\section{Experimental Setup}
\label{sec:setup}
\subsection{Simulation and perception setup}

\begin{wraptable}[20]{r}{0.53\columnwidth}
\centering
\vspace{-20pt}
\caption{Experimental parameters. F/D/T denote data splits.}
\label{tab:setup}
\setlength{\tabcolsep}{1.5pt}
\begin{tabular}{@{}ll@{}}
\toprule
Parameter & Value \\
\midrule
Layouts F/D/T & 8/8/16 \\
Episodes per split & 64 \\
Runs F/D/T & 2/2/1 \\
RGB-D & $640{\times}480$, 2 Hz \\
DINO/assoc. gate & .10/.49 \\
Prec./acq./loc. & .992/1/.819 \\
Pixels/lag-1 corr. & $\geq25$/.834--.960 \\
$\tau$ I/T/A & .50/.50/.88 \\
$\tau$ P/M & .99/.99 \\
Recall/hold & .80 at 30 s/2 s \\
Histories/miss frac. & 32/30\% \\
Pose $\sigma$/corr. & 3 cm, $2^\circ$/3 s \\
Native test episodes & 64 \\
Pareto $\alpha$/range & 1.5/1--30 s \\
NLL win./bootstrap & 10 s/10,000 \\
\bottomrule
\end{tabular}
\end{wraptable}

Table~\ref{tab:setup} summarizes the benchmark spanning four layout families and four scenarios (Fig.~\ref{fig:setup}(a,b)). Grounding DINO Tiny proposals pass deterministic association before SAM 2.1 segmentation. Localization coverage uses eligible correct matches; lag-one correlations from known-present captures above the visibility gate show temporal dependence, but not a specific residual frontend state.

All filters use the shared recursion. Fitting estimates parameters; development selects $\tau$ to minimize false departures under the tabulated recall/hold rule.

\subsection{Experiments and statistics}

\textbf{Dependence.} This intervention asks whether filters assign different evidential weight to the same number of misses when they occur in a run. It uses exact-pose retained/departed histories and the miss fraction in Table~\ref{tab:setup}. Random misses sample eligible frames without replacement; clustering centers one run. Paired streams fix count, route, truth, and post-departure observations (Fig.~\ref{fig:setup}(c)), but not the missed frames' $q_t$ multiset. This is a fixed-count cluster stress test, not an opportunity-matched permutation. \textbf{Opportunity.} Point-H and Marg-H isolate pose marginalization under exact pose and the tabulated moderate correlated error for out-of-view and occluded targets. \textbf{Native/mismatch.} The native test asks whether controlled conclusions survive the fixed RGB-D frontend by comparing Adapt-$P_D$, Point-H, and Marg-H under the same error. Descriptive mismatch tests reuse retained/departed histories at exact pose with Pareto outages or target/layout-specific azimuth sectors.

The lead metric is condition-balanced NLL, a strictly proper score \cite{gneiting2007scoring}. NLL is averaged within the tabulated informative window, then equally across condition types and layouts: unchanged-clear, unchanged-difficult, first informative old-location revisit after departure, and relocation/reacquisition. This prevents long easy intervals from dominating. Sensor NLL scores the pre-update acceptance probability conditional on the known-present target state; predictive NLL scores the filter-marginalized acceptance forecast against the same accepted-correct outcome. Decision endpoints are false-departure incidence, departure recall, and restricted delay, capped at the recall horizon when no alarm occurs. The layout is the independent unit. Confidence intervals use paired, family-stratified layout bootstrap replicates at the count in Table~\ref{tab:setup} \cite{efron1979bootstrap}. The long-cluster and native Marg-H--Adapt-$P_D$ contrasts use paired, family-stratified sign-permutation tests with Holm correction \cite{holm1979procedure}.

\section{Results and Discussion}
\label{sec:results}
\begin{figure*}[t]
  \centering
  \includegraphics[width=0.97\textwidth]{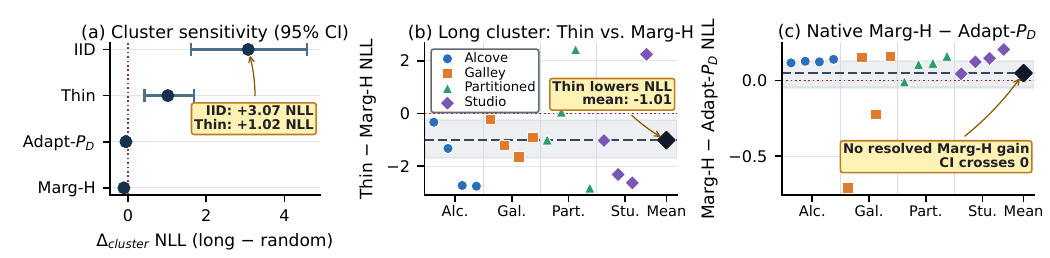}
  \caption{Paired uncertainty and layout-level effects. (a) Random-to-cluster NLL change with 95\% family-stratified layout-bootstrap intervals. (b) Long-cluster Thin$-$Marg-H NLL by layout; negative favors thinning. (c) Native Marg-H$-$Adapt-$P_D$ NLL by layout; the overall 95\% interval crosses zero. Colors denote layout families; diamonds and bands show paired means and 95\% intervals.}
  \label{fig:headline}
\end{figure*}

\subsection{Fixed-count clustering changes accumulated evidence}

The paired random-to-cluster effect in Fig.~\ref{fig:headline}(a) is 3.073 NLL for IID (95\% CI: 1.623--4.572), rising from 0.841 to 3.913; Thin reduces it to 1.020 (0.425--1.683). Adapt-$P_D$ and Marg-H change by only $-0.050$ ($-0.080$--$-0.018$) and $-0.102$ ($-0.122$--$-0.082$), but their dispersed-miss NLLs are 3.440 and 3.673. IID has the lowest dispersed-miss NLL but assigns excessively strong negative evidence under clustering. Adapt-$P_D$ and Marg-H reduce cluster sensitivity at higher dispersed-miss NLL, with Thin intermediate.

Under long clustering, Thin improves NLL over Marg-H by 1.014 (0.258--1.702), Adapt-$P_D$ by 0.833 (0.095--1.506), and IID by 1.356 (0.310--2.398). Marg-H exceeds Adapt-$P_D$ by 0.180 (0.154--0.208; Holm-adjusted $p<0.001$), so its added structure does not improve this stress result. The alarm metric saturates, every method has zero false departures under random misses and one under clustering, whereas NLL resolves probability misallocation.

\subsection{Opportunity and native RGB-D}

With exact pose, Point-H and Marg-H coincide at 0.0867 persistence NLL. Under the tested moderate error (3-cm/$2^\circ$, 3-s correlation), marginalization reduces persistence NLL by 0.0025 (0.0788 to 0.0763), but worsens sensor/predictive NLL by 0.0146/0.0147 (to 0.3048/0.3034). Other pose regimes remain untested.

\begin{table}[h]
\caption{Native frontend and held-out mismatch results. FD: false-departure incidence; Rec.: 30 s recall; Del.: restricted delay. $\dagger$ Descriptive stress tests; Point-H=Marg-H there under exact pose. Bold denotes the lowest observed value, not significance.}
\label{tab:c}
\centering
\setlength{\tabcolsep}{2.7pt}
\begin{tabular}{llrrrr}
\toprule
Condition & Method & NLL & FD & Rec. & Del. \\
\midrule
Native & Adapt-$P_D$ & \textbf{1.636} & \textbf{0.354} & 0.875 & 26.9 \\
 & Point-H & 1.684 & 0.396 & \textbf{0.938} & \textbf{25.1} \\
 & Marg-H & 1.684 & 0.396 & 0.875 & 25.3 \\
\midrule
Heavy-tail$^\dagger$ & Adapt-$P_D$ & \textbf{3.370} & 0.125 & 0.938 & 27.0 \\
 & Point-H & 3.587 & 0.125 & 1.000 & 25.5 \\
 & Marg-H & 3.587 & 0.125 & 1.000 & 25.5 \\
\midrule
Viewpoint$^\dagger$ & Adapt-$P_D$ & \textbf{3.140} & 0.688 & 0.938 & 25.5 \\
 & Point-H & 3.453 & 0.688 & 0.938 & 23.9 \\
 & Marg-H & 3.453 & 0.688 & 0.938 & 23.9 \\
\bottomrule
\end{tabular}
\end{table}

Under native RGB-D, Adapt-$P_D$ has the lowest observed NLL and false-departure incidence (Table~\ref{tab:c}). Marg-H minus Adapt-$P_D$ is $+0.0480$ ($-0.0468$--$+0.1292$), Holm-adjusted $p=0.462$; no structured-reliability advantage is resolved. Layout effects are heterogeneous (Fig.~\ref{fig:headline}(c)), and Adapt-$P_D$ also has lower observed NLL in both descriptive mismatch conditions. Thin has the lowest long-cluster NLL, an advantage confined to the dependence intervention.

\subsection{Interpretation and scope}

Relative to IID, the cluster penalty decreases by 2.053 NLL for Thin (95\% CI: 1.120--3.043), 3.122 for Adapt-$P_D$ (1.696--4.596), and 3.174 for Marg-H (1.724--4.670). All intervals exclude zero, but only Thin retains dispersed-miss NLL near IID's scale. Equation~\eqref{eq:jensen} explains why shared failures invalidate IID evidence multiplication; ordering additionally depends on the temporal model. IID treats each miss as fresh evidence, Thin limits admission, and latent states weaken subsequent updates. Small negative Adapt-$P_D$/Marg-H changes indicate near-invariance in effect size, not evidence that clustering is intrinsically beneficial.

Thin uses IID's single-frame likelihood but suppresses redundant miss updates. It yields lower clustered NLL than Marg-H. Adapt-$P_D$ permits reliability drift; Marg-H adds nominal/degraded semantics without a resolved native gain.

Thresholded alarms erase graded probability error: all methods trigger the same clustered-condition alarm, whereas proper scores expose probability differences. In the controlled cluster stress test, thinning reduces NLL without a latent reliability state. Under the native frontend, Adapt-$P_D$ has the lowest observed NLL; the unresolved Marg-H contrast does not justify additional state semantics. Neither choice is universal because IID has the lowest dispersed-miss NLL, whereas Thin's demonstrated advantage is restricted to the controlled cluster intervention.

Because miss-frame $q_t$ values are unmatched, the contrast combines adjacency with the centered run's position along a varying-opportunity sequence. Pairing removes count, route, truth, and post-departure-stream differences, but not this factor: the result is cluster sensitivity, not a universal ranking.

Limits include simulation, one test realization for each layout and scenario, one fixed RGB-D frontend, and 16 independent layouts. Intervals quantify cross-layout, not cross-route or real-domain variation; mismatch tests are descriptive. The local $L/E/A$ state excludes multi-object birth, identity recovery, and global association. Thus claims concern temporal evidence accumulation for local persistence, not global association or physical-domain transfer.

\section{Conclusion}
\label{sec:conclusion}
Repeated RGB-D misses need not carry equal evidence. A fixed-count test reveals a 3.073 NLL IID cluster penalty: Thin improves clustered NLL, while IID has the lowest dispersed-miss NLL. Adapt-$P_D$ has the lowest observed native RGB-D NLL; its Marg-H difference is unresolved. The design question is therefore how much new evidence each correlated miss contributes, not whether misses should be ignored. Unmatched miss-frame opportunities limit the claim to cluster sensitivity, not a pure order effect.

\textbf{AI Disclosure:} OpenAI ChatGPT was used for code refinement and grammar review. The authors verified all suggested changes and remain fully responsible for the manuscript content.

\clearpage
\bibliographystyle{IEEEbib}
\bibliography{cite}

\end{document}